\pdfoutput=1
\documentclass{article}

\usepackage{microtype}
\usepackage{booktabs}
\usepackage{stfloats}

\usepackage{hyperref}

\let\HyAddcontentsline\addcontentsline

\usepackage[preprint]{icml2026}
\makeatletter\renewcommand{\ICML@preprint}{\textit{Preprint. December 3, 2026.}}\makeatother

\ifdefined\ispreprint\let\addcontentsline\HyAddcontentsline\fi

\usepackage{mathtools}

\usepackage[capitalize,noabbrev]{cleveref}

\usepackage{listings}

\icmltitlerunning{Async Attention}

\hypersetup{pdfsubject={}, pdfcreationdate={D:20261203000000Z}, pdfmoddate={D:20261203000000Z}}
\begin{document}

\twocolumn[
  \icmltitle{Async Attention}

  \begin{icmlauthorlist}
    \icmlauthor{Jonas Knupp}{aa,tud,lab}
    \icmlauthor{Sohir Maskey}{aa}
    \icmlauthor{Philipp Scholl}{aa}
    \icmlauthor{Kristian Kersting}{tud,lab,hai,dfki}
  \end{icmlauthorlist}

  \icmlaffiliation{aa}{Aleph Alpha Research}
  \icmlaffiliation{tud}{TU Darmstadt}
  \icmlaffiliation{lab}{Lab1141}
  \icmlaffiliation{hai}{Hessian.AI}
  \icmlaffiliation{dfki}{DFKI}

  \icmlcorrespondingauthor{Jonas Knupp}{jonas.knupp@aleph-alpha-research.com}

  \icmlkeywords{Machine Learning, Deep Learning, Efficiency, LLM Inference, CPU Offloading, KV Cache, Long Context, Latency, Decoding, Transformer, Mixture of Experts (MoE), Attention, Sparse Attention, Async Attention, Async Operations (Async Ops)}

  \vskip 0.35in

  {\centering
  \includegraphics[width=\textwidth]{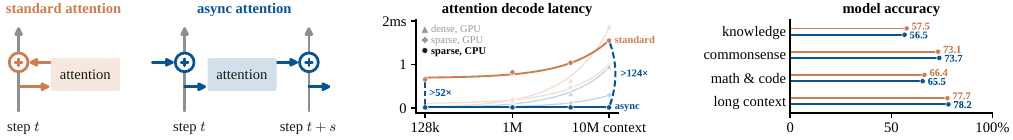}
  \captionof{figure}{
    Standard vs.\ async attention.
    Async attention delays the use of its results to later tokens/layers.
    This allows flexible parallelization, batching, KV offload, and sparse attention on CPU, for constant GPU memory and large speedup of attention decode.
  }
  \label{fig:headline}
  }
  \vskip 0.25in

]

\printAffiliationsAndNotice{}

\begin{abstract}
Long-context LLM decoding is slow and memory-intensive since layers wait for attention to read a growing KV cache that fills scarce GPU memory.
We introduce asynchronous attention (async attention), which delays the use of attention outputs to later steps, taking attention off the critical path.
During decode, async attention can run in parallel with subsequent layers, be batched across adjacent tokens to share KV-cache reads, or run as sparse attention/retrieval on CPU over an offloaded KV cache / vector database, hiding its latency while keeping GPU memory usage constant.
Prefill and sequence-parallel training are not sped up.
We run controlled ablations at a scale of $\sim$12B-parameter MoEs and $\sim$3.5T training tokens.
Average accuracy drops by 0.3 percentage points.
In exchange, across context lengths of 128k{}--10M{}, async attention reduces the attention decode latency by 1.9--4.9$\times$ (dense on GPU), 3.3--7.5$\times$ (sparse on GPU), and at least 52--124$\times$ (sparse on CPU).

\end{abstract}

\section{Introduction}

Large language models (LLMs) decode tokens through sequential layers, including attention \citep{bahdanau2015attention,vaswani2017attention}, which reads a growing key-value (KV) cache from memory.
At long contexts, these reads can dominate decode latency, leaving compute underutilized.
The KV cache also occupies ever more of the scarce high-bandwidth memory (HBM), and offloading it to cheaper host RAM or SSD adds latency.
Decoding and memory are thus a major bottleneck and cost in inference and reinforcement learning \citep{gholami2024memorywall,ma2026llminferencehw}.

A central issue is that each layer waits for its attention output, so attention latencies add up across layers.
We relax this dependency with \emph{asynchronous attention} (async attention), which uses an attention output at a later token or layer instead of immediately where attention is called (\cref{fig:headline}).
This allows subsequent layers to proceed without waiting for the attention output of the current layer.
More generally, asynchronous operations (async ops) extend this to any causality-preserving output shift of any operation, such as communication-heavy mixture-of-experts (MoE).

In this work, we study a one-token shift of attention outputs (which may be seen as next-attention prediction akin to next-token prediction).
On GPU, the one-token slack lets async attention run on a side stream in parallel with subsequent layers, or be batched across adjacent tokens that then share one KV-cache read.
On CPU, it suffices to hide the latency of the GPU--CPU roundtrip and sparse attention/retrieval over an offloaded KV cache / vector database.
The bulk of the cache then stays in larger, cheaper host memory.

In the following, we point out the main contributions and limitations of this work:

\paragraph{Contributions:}
We introduce async attention and, more generally, async ops: delaying the use of the result of an operation, such as attention, increases scheduling flexibility and allows overlapping and batching across layers and tokens.
Our results come from controlled ablations on a modern MoE architecture, with production-grade data and training pipelines, covering pre- and mid-training and long-context SFT on $\sim$3.5T total tokens.
They show that async attention can be trained into a model with standard attention by continued training.
In our experiments, compared to standard attention, async attention lowers accuracy by 0.3 percentage points (pp) on average over benchmark categories (knowledge, commonsense, math, code, and long context).
In exchange, async attention can reduce the attention decode latency across context lengths of 128k{}--10M by 1.9--4.9$\times$ (dense on GPU), 3.3--7.5$\times$ (sparse on GPU), and 52--124$\times$ (sparse on CPU).
The latter keeps attention memory on GPU constant at 1.1 MB regardless of context length, at the cost of host memory and compute.
Among compared related work, async attention on CPU sits far ahead at the Pareto front regarding decode latency vs.\ GPU memory.

\paragraph{Limitations:}
Async attention degrades accuracy by 0.3{}\,pp on average over benchmark categories (details in \cref{sec:results}), so adopting it is a deliberate trade-off between decode efficiency and accuracy.
We did not test related work in terms of accuracy.
Moreover, async attention with token-shifting alone only accelerates decoding, not prefilling/indexing or sequence-parallel training.
We assume already prefilled/indexed KV caches and focus on decoding, since this is bound by memory access and a major cost in current practice \citep{gholami2024memorywall,ma2026llminferencehw}.
Further, parallel async attention needs spare compute capacity on GPU or CPU for speedups, as it merely invests throughput capacity into latency improvements.
(Token-batched async attention is the exception, as it increases arithmetic intensity.)
In addition, note that attention on CPU deliberately shifts memory and work to the host and is subject to complexity, efficiency, and accuracy characteristics of the chosen sparse vector search algorithm and its hyperparameters.
Our work focuses only on asynchrony, not on optimizing sparse attention on CPU.
Lastly, our experiments are limited to language models with $\sim$12B parameters.

\section{Related Work}

\paragraph{Relaxed computation-graph dependencies:}
\citet{wang2021gptj} parallelize attention and feedforward operations by running both on the same input instead of sequentially, which was later adopted by \citet{chowdhery2023palm}.
\citet{zhang2025ladder} feed modules stale inputs to overlap tensor-parallel communication with computation.
\citet{cutler2025stagformer} let a second layer stack attend only to a first stack's layer outputs of earlier tokens, running both stacks in parallel.
\citet{cai2025alspec} speculatively run subsequent operations on approximate attention outputs.
ScoutAttention \citep{zhang2026scoutattention} predicts the next layer's query to start CPU attention one layer ahead.
Similarly, SparDA \citep{fu2026sparda} predicts the next layer's top-$k$ KV blocks to prefetch them from host memory one layer ahead.
In contrast, we delay the consumption of an attention output itself, with a causal shift along the sequence and/or depth dimension and without dedicated prediction components.
Our highlighted case of a one-token shift increases the slack in latency from one layer to all layers (50 in our case), which allows overlapping up to $\sim$50$\times$ longer attention latency and thus yields substantially faster decode (\cref{sec:results}).

\paragraph{KV offloading:}
vLLM \citep{kwon2023vllm} allows conventional offloading by swapping KV blocks between host memory and HBM as needed per request.
FlexGen \citep{sheng2023flexgen} overlaps KV transfers with computation on a fixed schedule.
Others fetch KV entries more finegrained:
  InfiniGen \citep{lee2024infinigen} those predicted for the next layer,
  AsyncTLS \citep{hu2026asynctls} blocks selected with the previous step's query,
  and RetroInfer \citep{chen2026retroinfer} key clusters retrieved with a centroid index into a GPU cache, waiting for retrieval and cache misses.
Further, NOSA \citep{huang2026nosa} trains sparse attention to keep most selected blocks across steps, shrinking transfers.
Nonetheless, fetched KV entries still occupy GPU memory and transfers are limited by PCIe latency and bandwidth.
Instead, FastDecode \citep{he2024fastdecode}, RetrievalAttention \citep{liu2024retrievalattention}, HGCA \citep{deng2025hgca}, and optionally FlexGen, keep all or most of the KV cache in host memory and compute attention on CPU.
However, layers then have to wait for the relatively slow CPU and GPU--CPU roundtrips.
In contrast, our async attention avoids this by consuming its outputs in a later tokens/layers.
Long latencies are thus fully or partially hidden.
Overall, asynchrony hides latency rather than reducing it, so it could be complemented by other mentioned approaches like RetroInfer, improving accuracy and efficiency of sparse attention \citep{chen2026retroinfer}.
We leave this to future work, as we focus here on an unconfounded evaluation of async attention itself.

\paragraph{Sparse attention:}
Attending to only a subset of the full KV cache is an increasingly popular approach to accelerate attention.
For instance, the training-free Quest method \citep{tang2024quest} selects relevant KV pages using query-dependent importance estimates.
Trainable approaches include Native Sparse Attention \citep{yuan2025nsa}, which combines compressed, selected, and local attention;
InfLLM-V2 \citep{zhao2026infllmv}, which selects blocks using pooled keys while reusing dense-attention parameters;
and DeepSeek Sparse Attention \citep{deepseekai2025deepseekv32}, which uses a learned indexer for fine-grained token selection.
Such sparse attention approaches still run on GPU, occupying its HBM, and they still have a per-token linear runtime complexity in the context length, due to relying on dense search over indexer keys.
Since sublinear search is dominated by random memory access latency, it tends to underuse compute and memory bandwidths of modern hardware.
Async attention can hide this latency on GPU side streams, investing throughput capacity into latency improvements.

\newpage

\section{Methods}

We start with a general formulation of asynchronous operations, applicable to various types of model components (\cref{sec:async-ops}).
We then focus on a concrete and simple instantiation of async attention (\cref{sec:async-attn}), and discuss multiple example implementation approaches on CPU and GPU (\cref{sec:async-attn-gpu,sec:async-attn-cpu}).

\subsection{Async Operations}
\label{sec:async-ops}

Let $y_t = \operatorname{op}(x_t)$ be the output of operation $\operatorname{op}$ at time $t$.
We define its asynchronous version (async $\operatorname{op}$) as a causality-preserving time-shifted operation,
\begin{equation}
  \hat{y}_{t} = y_{t-s} = \operatorname{op}(x_{t-s}),
\end{equation}
where $s \ge 0^D$, $s \neq 0^D$, is the static or dynamic shift in a $D$-dimensional time lattice.

The delayed consumption of outputs allows async ops to be executed with more scheduling freedom, e.g.\ overlapped with other compute or I/O, batched across time, and/or reordered for improved cache utilization (\cref{sec:async-attn-gpu}).

For instance, operation $\operatorname{op}$ may be an attention or feedforward module and time $t$ may correspond to a (token, layer) point of a Transformer model.
A shift $s = (n, m)$ corresponds to delaying the use of an output by $n \ge 0$ tokens and $m \ge 0$ layers, maintaining causality.
In this work, we focus on async attention with token shift $n = 1$ and no layer shift ($m = 0$).
This provides sufficient scheduling freedom while keeping the implementation and analysis simple.

\subsection{Async Attention}
\label{sec:async-attn}

We consider a single attention head with input row $x_t$ at token $t$, head dimension $d$, and normalization omitted.
Keys $K_{\le t}$ and values $V_{\le t}$ contain rows $k_i = x_i W_K$ and $v_i = x_i W_V$ of tokens $i \le t$, respectively.
With query $q_t = x_t W_Q$, scaled dot-product attention \citep{vaswani2017attention} outputs
\begin{equation}
  y_t = \operatorname{softmax}\!\Big(\frac{q_t K_{\le t}^\top}{\sqrt{d}}\Big) V_{\le t} W_O.
\end{equation}
Async attention with an $n$-token shift ($n \ge 1$) differs from standard attention only in that it uses the attention output from $n$ tokens earlier:
\begin{align}
  h_t &= x_t + y_t, && \text{(standard)} \\
  \hat{h}_t &= x_t + y_{t-n}, && \text{(async, $n$-token shift)}
\end{align}
with $y_i = 0$ for $i \le 0$.
Such async attention thus takes $y_t$ off the critical path of token $t$, only reading it when token $t+n$ reaches the corresponding layer.
Hence, it can run in parallel with the remaining layers of token $t$, the $n-1$ tokens in between, and the earlier layers of token $t+n$, and can be scheduled flexibly for improved cache utilization, as described in \cref{sec:async-attn-gpu}.

\subsection{Async Attention on GPU}
\label{sec:async-attn-gpu}

\paragraph{Prefill:} For training and within prefilling chunks, async attention can be run sequence-parallelized on GPU.
The attention output $y$ is shifted, with zero-padding, by $n$ tokens forward, before being added to the residual stream $x$ as usual.
With tokens along the first dimension and no sequence packing, a basic implementation is straightforward:
\begin{align*}
  \texttt{$x$} &\texttt{ += $y$} && \text{(standard)} \\
  \texttt{$x$[$n$:]} &\texttt{ += $y$[:-$n$]} && \text{(async, $n$-token shift)}
\end{align*}

\begin{algorithm}[tb]
\caption{
  Basic implementation of async attention on side streams.
  Attention for token $t$ runs on side stream $S_{t \bmod n}$, with causal attention $\operatorname{attn}(Q, K, V)$.
  Work for $y_t$ can overlap with work up to the same layer at token $t+n$.
  The shown example cycles through $n$ side streams (assuming a single layer), though schedule tuning may adjust this.
  Not shown here: position encoding, QK normalization, option to run projections on side streams, and other variations.
}
\label{alg:streams}
\begin{algorithmic}
\STATE append $x W_K, x W_V$ to $K, V$
\STATE wait for $S_{t \bmod n}$
\STATE on $S_{t \bmod n}$: $y_t \gets \operatorname{attn}(x W_Q, K, V) W_O$
\STATE $x \gets x + y_{t-n}$
\end{algorithmic}
\end{algorithm}

\begin{figure}[b]
\centering
\includegraphics[width=\columnwidth]{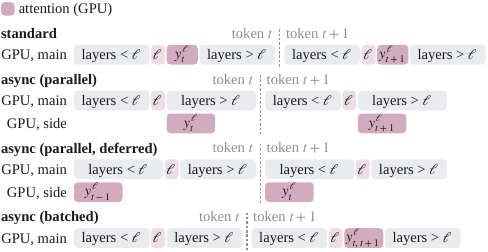}
\caption{
  Decode schedules for standard and async attention of layer $\ell$ on GPU.
  Top: standard attention, where layers $>\ell$ wait for $y_t^\ell$.
  Below: async attention, where $y_t^\ell$ is used only at token $t+1$, so it runs on a side stream beside layers $>\ell$ (parallel), is launched at the start of token $t+1$ (parallel, deferred), or runs together with $y_{t+1}^\ell$ in a single call to share one KV cache read (batched).
  Not to scale. For traces see \cref{fig:traces,fig:sparse-gpu-traces,fig:dense-traces}.
}
\label{fig:schedules}
\end{figure}

\paragraph{Parallel decode:} During decoding on CUDA-capable GPUs, one may execute async attention on CUDA side streams (\cref{alg:streams,fig:schedules}).
This allows overlapping it with other work, like I/O, MLPs, and attention of other layers\slash tokens.
For latency-critical inference, such parallelization can use GPU throughput capacity to improve latency, as we show in \cref{sec:results}.
Crucially, since attention kernels typically occupy all streaming multiprocessors (SMs) by splitting the KV cache over thread blocks, launching async attention naively on a side stream can block the GPU and prevent subsequent layers from running concurrently.
We therefore limit the number of KV splits per async attention kernel call, leaving sufficient SMs for concurrent work.
Async attention itself then takes longer, but overall latency still improves by better overlap and utilization of hardware.
Lastly, while CUDA graphs prohibit running on streams across graph boundaries, cross-token asynchrony can be achieved in multiple ways: multi-token full-graph compilation; separate graphs for async attention; launching late layers' async attention deferred, in a subsequent token graph; or running token-batched as described next.

\begin{algorithm}[tb]
\caption{
  Basic implementation of async attention batched across ${n+1}$ tokens.
  At every $(n+1)$-th token $t$, attention for tokens ${t-n}$ to $t$ runs together, with causal attention $\operatorname{attn}(Q, K, V)$.
  The shared attention call reads $K$ and $V$ from memory only once for ${n+1}$ tokens, for an attention decode speedup of up to $(n+1)\times$.
  Not shown here: position encoding, QK normalization, and other variations.
}
\label{alg:batching}
\begin{algorithmic}
\STATE append $x W_K, x W_V$ to $K, V$
\STATE $q_t \gets x W_Q$
\IF{$t \bmod (n+1) = 0$}
  \STATE $[y_{t-n}; \dots; y_t] \gets \operatorname{attn}([q_{t-n}; \dots; q_t], K, V) W_O$
\ENDIF
\STATE $x \gets x + y_{t-n}$
\end{algorithmic}
\end{algorithm}

\paragraph{Batched decode:} Naively parallelized async attention does not change the arithmetic intensity of the workload.
Thus, for already saturated GPUs, it can lead to contention, as compute and memory bandwidth are shared among streams.
We therefore consider async attention batched across adjacent steps, since their execution no longer needs to be sequential.
With an $n$-token shift, only every $(n+1)$-th token runs the attention call, processing also the queries of its preceding $n$ tokens (\cref{alg:batching}).
Attention then takes longer, but this is amortized over $n+1$ tokens.
Importantly, token batching (or layer batching with cross-layer KV-cache sharing, as in \citet{brandon2024cla,wu2024lckv,sun2024yoco}) allows reuse of KV-cache reads from memory.
Since decode speed is usually bound by memory reads, sharing the same cache read for ${n+1}$ adjacent tokens can yield a speedup of up to $(n+1)\times$, i.e.\ 2$\times$ in the case of the one-token shift we focus on (\cref{fig:attn-latency,tab:efficiency}).

\begin{figure*}[b]
\centering
\includegraphics[width=\textwidth]{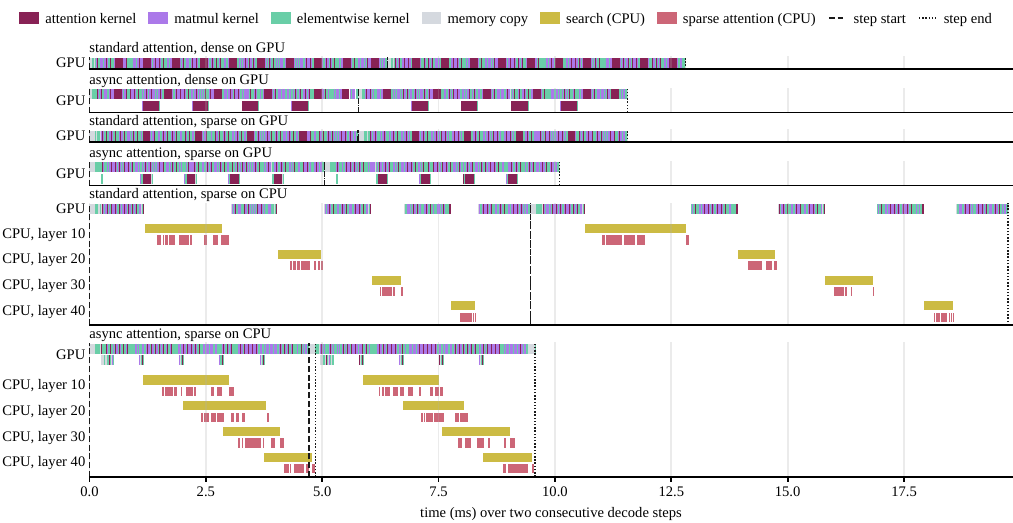}
\caption{
  Traces of GPU and CPU work for two steady-state decode steps at 1M context, batch size 1, on one B200.
  The GPU can have a main stream (first row) and side streams (rows below).
  Shown are two consecutive steps closest to median latency per configuration.
  Tracing inflates absolute times.
  Standard attention on CPU suffers from slow searches, yielding the worst latency.
  In contrast, async attention hides this work by overlapping it with subsequent layers and token, achieving even lower latency than with attention on GPU.
}
\label{fig:traces}
\end{figure*}

Basic decode schedules for async attention on GPU are sketched in \cref{fig:schedules}.
In practice, however, we use a hybrid approach, auto-tuned per context length, layer index, model architecture, hardware, throughput vs.\ latency preferences, and more.
Some variants of this are shown in \cref{fig:traces,fig:sparse-gpu-traces,tab:efficiency,app:efficiency-all}.
Since the computations and results for all schedules are mathematically equivalent (up to kernel-dependent numerics), schedules can be chosen flexibly without retraining.

\pagebreak

\subsection{Sparse Async Attention on CPU}
\label{sec:async-attn-cpu}

\begin{figure}[b]
\centering
\includegraphics[width=\columnwidth]{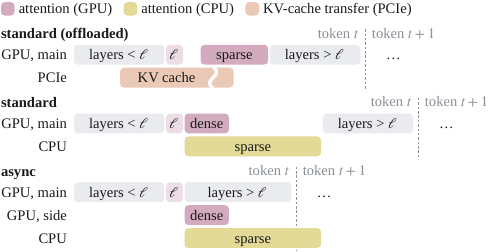}
\caption{
  Decode schedules with KV-offloaded sparse attention of layer $\ell$.
  Top: standard attention with conventional offloading, where KV moves back to GPU as needed.
  Below: sparse attention on CPU over the bulk of the KV cache, either standard/blocking (middle) or async (bottom), with a selected KV subset attended on GPU.
  Not to scale. For traces see \cref{fig:traces,fig:sparse-gpu-traces}.
}
\label{fig:schedules-cpu}
\end{figure}

In the following, we explore async attention in combination with KV offloading to host memory, with a similar approach to \cref{alg:streams} but executing sparse attention on CPU (\cref{fig:schedules-cpu}).
In usual deployments, where the model runs on GPUs, the CPUs are underutilized and thus offer untapped potential.
Besides compute, CPUs provide access to cheaper and larger DRAM than HBM for GPUs.
This allows much larger KV caches and thus alleviates a main bottleneck of long-context inference.

Conventional KV-cache offloading moves KV caches back to GPU when needed for attention.
This is slow, bandwidth-intensive, and still requires sufficiently large HBM for efficient attention on GPU.
In contrast, our sparse async attention on CPU keeps KV caches mostly on CPU, freeing up large amounts of bandwidth and HBM space.
In addition, async attention hides transfers and CPU attention latencies by overlapping them with the remaining GPU work.
While the bulk of the KV cache stays on CPU, we keep a prefix and sliding window suffix on GPU for dense attention.

In contrast to sparse attention on GPU, sparse async attention on CPU can leverage much more sophisticated search algorithms that are usually inefficient to run on GPUs.
This may yield better recall and accuracy with increased sparsity on larger KV caches / vector databases.
In this work, we use Hierarchical Navigable Small World (HNSW) \citep{malkov2020hnsw} for approximate nearest neighbor search.
However, this choice is merely an example.
Depending on requirements, other search algorithms may be used.
On CPU, there is already a wide variety of existing implementations, thoroughly optimized for large vector databases.
Since our work focuses on asynchrony, not on the choice of search algorithm, we refer to other work \citep{ma2023vdbsurvey,pan2024vdbms,song2026diskvss} for the evaluation of search algorithms and their trade-offs.

\subsection{Model Architecture}

For our experiments, we control the full pipeline to ensure a fair comparison between standard baselines and async models.
To reduce confounding factors, we use the same base model architecture, hyperparameters and training data for all variants.
For detailed hyperparameters see \cref{app:hparams}.

We use a 50-layer MoE Transformer \citep{shazeer2017moe}, with 6 of 384 experts active per token and layer, plus one shared expert \citep{dai2024deepseekmoe}, each with intermediate size 192 and hidden size 1024.
The model has a 128k-token vocabulary and 11.9B total parameters, with 0.65B parameters active per token (not counting 0.13B of input embeddings).
Its grouped-query attention (GQA) \citep{ainslie2023gqa} has 20 query heads, 2 key-value heads, head size 128, and QK normalization \citep{dehghani2023vit22b} via RMSNorm \citep{zhang2019rmsnorm}.
Every fifth layer uses full-attention without positional encoding \citep{kazemnejad2023nope}. The remaining layers use sliding-window attention (SWA) \citep{beltagy2020longformer} with window size 512 and rotary position embedding (RoPE) \citep{su2024roformer}.

For async models, we right-shift attention outputs of layers 10, 20, 30, and 40 by one token. (See also the layer sensitivity analysis in \cref{sec:results,app:layers}.)
For sparse attention models, we use token-level top-$k$ attention ($k = 64$) for these layers, while the remaining layers use SWA, again following \citet{beltagy2020longformer}.
Sparse attention layers attend densely to a prefix and sliding window suffix of size 512, as is common \citep{xiao2024infllm,xiao2024streamingllm,han2024lminfinite,liu2024retrievalattention}.
Attention over prefix and suffix is computed in one combined attention call on GPU, which async models run on an async schedule as in \cref{sec:async-attn-gpu}.
The prefix maintains attention sinks and initial prompt details, while sliding windows provide local details and more time to asynchronously offload and index KV blocks on CPU before being needed.
In total, sparse async attention on CPU achieves the combination of constant GPU memory use, low latency, and sublinear per-token compute with respect to context length.
To stress-test async attention, we restrict the sparse models such that only the full-attention layers can attend to the context before a question, which prevents async models from leaking answers (e.g.\ needles) through their non-async SWA receptive fields.

For sequence-parallel sparse attention during training and prefill, we implement a top-$k$ sparse attention kernel via CuTe DSL \citep{cecka2026cute}, following flash attention 4 \citep{zadouri2026flashattention4}.
During decoding, we execute approximate top-$k$ sparse attention on CPU via parallelized HNSW (\emph{sparse, CPU}), with graph degree 128, construction beam width 2000, and search beam width 256.
As ablations, we also test conventional dense attention (\emph{dense, GPU}) and exact top-$k$ (\emph{sparse, GPU}). The latter does not use block-wise sparsity since it is meant to isolate the accuracy effect of sparsity and approximate top-$k$.

\begin{figure*}[b]
\centering
\includegraphics[width=\textwidth]{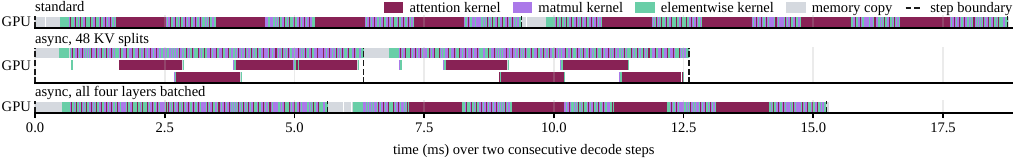}
\caption{
  Traces with sparse attention on GPU at 10M context.
  Methodology and visualization like \cref{fig:traces}.
  In this setting, async attention with parallel execution at 48 KV splits beats batching.
}
\label{fig:sparse-gpu-traces}
\end{figure*}

\subsection{Training}

We run pre-training, mid-training, and long-context supervised fine-tuning (SFT), spanning $\sim$3.5T tokens (205,744 optimizer steps).
\Cref{app:hparams} lists all hyperparameters.

\paragraph{Training stages:}
Pre-training runs for 3.35T tokens at 16k context length on a pool of web texts, code, instruction following, scientific and technical text, and legal and public-sector data.
Mid-training runs for 80B tokens at 64k context, dropping the lower-quality web-crawl tiers and shifting weight from web texts to agentic, STEM, and specialized data.
SFT runs for 18.5B tokens at 256k context on conversations covering chat, code, math, science, tool use, safety and alignment, and long context.
More details about each stage's datasets and mixing are in \cref{app:training_data}.

\paragraph{Architecture ablations:}
We train four model variants: standard attention (baseline), sparse attention, async attention, and sparse async attention.
This yields standard and async support for all our attention key selection methods: dense, sparse on GPU, and (approximate) sparse on CPU.
Async models start from partially pre-trained baseline checkpoints at 3.19T tokens, continuing only the remaining 168B pre-training tokens and the subsequent stages with async attention.
Sparse models start from densely mid-trained checkpoints.
In total, this saves compute and serves as validation that (sparse) async attention can be trained into a standard model through continued training.
In all cases, training remains fully sequence-parallelized (\cref{sec:async-attn-gpu}).

\section{Results}
\label{sec:results}

\paragraph{Accuracy:}
We test on a variety of benchmarks (\cref{app:benchmarks}), covering knowledge, commonsense, math, code, and long-context capabilities.
We use long-context benchmarks at 1M context length, except 128k--512k for HELMET.
Asynchrony for attention has a mixed but overall still clearly negative effect on accuracy (\cref{fig:headline,tab:accuracy}), degrading on average by 0.3{}\,pp across benchmark categories and attention key selection methods.
Long-context accuracy however depends more on attention key selection, resp.\ sparsity, than on asynchrony:
Standard vs.\ async attention yield 84.2{}\% vs.\ 84.4{}\% (dense on GPU), 81.7{}\% vs.\ 81.1{}\% (exact sparse on GPU), and 77.7{}\% vs.\ 78.2{}\% (approximate sparse on CPU).
Overall, we see asynchrony not as free gain but as trade-off between accuracy and efficiency, which should be used deliberately and depending on needs.

\begin{table}[tb]
\centering
\footnotesize
\setlength{\tabcolsep}{3pt}
\caption{
  Benchmark accuracies per configuration.
  Sparse variants use exact top-$k$ on GPU and approximate top-$k$ via HNSW on CPU, both with $k=64$.
  Async attention trained via CPT and SFT has a mixed but overall negative effect on accuracy ($-$0.3{}\,pp on average over categories).
  On long contexts (up to 1M{}), primarily sparsity and HNSW degrade accuracy, independent of asynchrony.
}
\label{tab:accuracy}
\begin{tabular}{@{}lc@{\hspace{\tabcolsep}}c@{\hspace{2\tabcolsep}\hspace{0.5em}}c@{\hspace{\tabcolsep}}c@{\hspace{2\tabcolsep}\hspace{0.5em}}c@{\hspace{\tabcolsep}}c@{}}
\toprule
Benchmark & \multicolumn{2}{c@{\hspace{2\tabcolsep}\hspace{0.5em}}}{dense} & \multicolumn{2}{@{}c@{\hspace{2\tabcolsep}\hspace{0.5em}}}{sparse} & \multicolumn{2}{@{}c@{}}{sparse} \\
 & \multicolumn{2}{c@{\hspace{2\tabcolsep}\hspace{0.5em}}}{GPU} & \multicolumn{2}{@{}c@{\hspace{2\tabcolsep}\hspace{0.5em}}}{GPU} & \multicolumn{2}{@{}c@{}}{CPU} \\
\cmidrule(lr){2-3}\cmidrule(lr){4-5}\cmidrule(l){6-7}
 & Std. & Async & Std. & Async & Std. & Async \\
\midrule
\multicolumn{7}{@{}l}{\textbf{Knowledge}} \\
MMLU & 56.8 & 56.4 & 60.8 & 60.8 & 60.8 & 60.8 \\
ARC-Challenge & 53.8 & 56.2 & 57.0 & 56.2 & 57.0 & 56.2 \\
TriviaQA & 54.6 & 54.0 & 54.8 & 52.6 & 54.8 & 52.6 \\
\textbf{Average} & 55.1 & \textbf{55.5} & \textbf{57.5} & 56.5 & \textbf{57.5} & 56.5 \\
\midrule
\multicolumn{7}{@{}l}{\textbf{Commonsense}} \\
HellaSwag & 68.6 & 66.0 & 67.2 & 68.0 & 67.2 & 68.0 \\
PIQA & 79.4 & 79.4 & 79.0 & 79.4 & 79.0 & 79.4 \\
\textbf{Average} & \textbf{74.0} & 72.7 & 73.1 & \textbf{73.7} & 73.1 & \textbf{73.7} \\
\midrule
\multicolumn{7}{@{}l}{\textbf{Math \& code}} \\
GSM8K & 80.4 & 76.4 & 80.2 & 79.6 & 80.2 & 79.6 \\
Minerva Math & 70.4 & 72.6 & 72.4 & 70.6 & 72.4 & 70.6 \\
HumanEval & 65.9 & 64.0 & 66.5 & 66.5 & 66.5 & 66.5 \\
MBPP & 45.2 & 45.6 & 46.4 & 45.2 & 46.4 & 45.2 \\
\textbf{Average} & \textbf{65.5} & 64.7 & \textbf{66.4} & 65.5 & \textbf{66.4} & 65.5 \\
\midrule
\multicolumn{7}{@{}l}{\textbf{Long context}} \\
RULER & 96.6 & 95.9 & 96.8 & 95.5 & 93.6 & 91.6 \\
HotpotQA & 55.0 & 57.9 & 47.1 & 46.4 & 43.6 & 46.4 \\
BABILong & 92.3 & 91.5 & 91.8 & 90.6 & 85.6 & 84.4 \\
HELMET & 92.7 & 92.4 & 91.0 & 91.8 & 88.1 & 90.5 \\
\textbf{Average} & 84.2 & \textbf{84.4} & \textbf{81.7} & 81.1 & 77.7 & \textbf{78.2} \\
\bottomrule
\end{tabular} {}
\end{table}

\begin{table}[tb]
\centering
\footnotesize
\setlength{\tabcolsep}{3pt}
\caption{
  Decode latency and peak memory per configuration.
  Measured as median over steps, like \cref{fig:attn-latency}.
  Async attention has the lowest latency in all cases, with absolute gains increasing for longer contexts.
  Best async schedule varies by case.
}
\label{tab:efficiency}
\begin{tabular}{@{}lc@{\hspace{\tabcolsep}}c@{\hspace{2\tabcolsep}\hspace{0.5em}}c@{\hspace{\tabcolsep}}c@{\hspace{2\tabcolsep}\hspace{0.5em}}c@{\hspace{\tabcolsep}}c@{}}
\toprule
Context & \multicolumn{2}{c@{\hspace{2\tabcolsep}\hspace{0.5em}}}{dense} & \multicolumn{2}{@{}c@{\hspace{2\tabcolsep}\hspace{0.5em}}}{sparse} & \multicolumn{2}{@{}c@{}}{sparse} \\
 & \multicolumn{2}{c@{\hspace{2\tabcolsep}\hspace{0.5em}}}{GPU} & \multicolumn{2}{@{}c@{\hspace{2\tabcolsep}\hspace{0.5em}}}{GPU} & \multicolumn{2}{@{}c@{}}{CPU} \\
\cmidrule(lr){2-3}\cmidrule(lr){4-5}\cmidrule(l){6-7}
 & Std. & Async & Std. & Async & Std. & Async \\
\midrule
\multicolumn{7}{@{}l}{\textbf{Attention latency (\textmu s/token)}} \\
128k & \phantom{00}45 & \phantom{0}\raisebox{0.3ex}{\scalebox{0.8}{$<$}}\textbf{12.5} & \phantom{0}95 & \phantom{0}\raisebox{0.3ex}{\scalebox{0.8}{$<$}}\textbf{12.5} & \phantom{0}656 & \raisebox{0.3ex}{\scalebox{0.8}{$<$}}\textbf{12.5} \\
1M & \phantom{0}174 & \phantom{0}\phantom{\raisebox{0.3ex}{\scalebox{0.8}{$<$}}}\textbf{36}\phantom{.0} & 189 & \phantom{0}\phantom{\raisebox{0.3ex}{\scalebox{0.8}{$<$}}}\textbf{32}\phantom{.0} & \phantom{0}820 & \raisebox{0.3ex}{\scalebox{0.8}{$<$}}\textbf{12.5} \\
4M & \phantom{0}630 & \phantom{\raisebox{0.3ex}{\scalebox{0.8}{$<$}}}\textbf{330}\phantom{.0} & 477 & \phantom{\raisebox{0.3ex}{\scalebox{0.8}{$<$}}}\textbf{113}\phantom{.0} & 1041 & \raisebox{0.3ex}{\scalebox{0.8}{$<$}}\textbf{12.5} \\
10M & 1878 & \phantom{\raisebox{0.3ex}{\scalebox{0.8}{$<$}}}\textbf{951}\phantom{.0} & 987 & \phantom{\raisebox{0.3ex}{\scalebox{0.8}{$<$}}}\textbf{295}\phantom{.0} & 1552 & \raisebox{0.3ex}{\scalebox{0.8}{$<$}}\textbf{12.5} \\
\midrule
\multicolumn{7}{@{}l}{\textbf{Model latency (ms/token)}} \\
128k & \phantom{0}4.9 & \phantom{0}\textbf{4.7} & 4.9 & \textbf{4.5} & \phantom{0}7.3 & \textbf{4.6} \\
1M & \phantom{0}6.2 & \phantom{0}\textbf{5.7} & 5.3 & \textbf{4.7} & \phantom{0}7.9 & \textbf{4.6} \\
4M & 11.0 & \phantom{0}\textbf{9.8} & 6.6 & \textbf{5.1} & \phantom{0}8.9 & \textbf{4.8} \\
10M & 22.5 & \textbf{18.8} & 8.9 & \textbf{6.2} & 11.2 & \textbf{4.9} \\
\midrule
\multicolumn{7}{@{}l}{\textbf{Async schedule}} \\
128k & \multicolumn{2}{c@{\hspace{2\tabcolsep}\hspace{0.5em}}}{parallel, 64 splits} & \multicolumn{2}{@{}c@{\hspace{2\tabcolsep}\hspace{0.5em}}}{parallel, 32 splits} & \multicolumn{2}{@{}c@{}}{parallel} \\
1M & \multicolumn{2}{c@{\hspace{2\tabcolsep}\hspace{0.5em}}}{parallel, 32 splits} & \multicolumn{2}{@{}c@{\hspace{2\tabcolsep}\hspace{0.5em}}}{parallel, 40 splits} & \multicolumn{2}{@{}c@{}}{parallel} \\
4M & \multicolumn{2}{c@{\hspace{2\tabcolsep}\hspace{0.5em}}}{batched} & \multicolumn{2}{@{}c@{\hspace{2\tabcolsep}\hspace{0.5em}}}{parallel, 40 splits} & \multicolumn{2}{@{}c@{}}{parallel} \\
10M & \multicolumn{2}{c@{\hspace{2\tabcolsep}\hspace{0.5em}}}{batched} & \multicolumn{2}{@{}c@{\hspace{2\tabcolsep}\hspace{0.5em}}}{parallel, 48 splits} & \multicolumn{2}{@{}c@{}}{parallel} \\
\midrule
\multicolumn{7}{@{}l}{\textbf{Attention GPU memory (GB)}} \\
128k & \multicolumn{2}{c@{\hspace{2\tabcolsep}\hspace{0.5em}}}{\phantom{0}0.134} & \multicolumn{2}{@{}c@{\hspace{2\tabcolsep}\hspace{0.5em}}}{\phantom{0}0.135} & \multicolumn{2}{@{}c@{}}{\textbf{0.001}} \\
1M & \multicolumn{2}{c@{\hspace{2\tabcolsep}\hspace{0.5em}}}{\phantom{0}1.074} & \multicolumn{2}{@{}c@{\hspace{2\tabcolsep}\hspace{0.5em}}}{\phantom{0}1.076} & \multicolumn{2}{@{}c@{}}{\textbf{0.001}} \\
4M & \multicolumn{2}{c@{\hspace{2\tabcolsep}\hspace{0.5em}}}{\phantom{0}4.295} & \multicolumn{2}{@{}c@{\hspace{2\tabcolsep}\hspace{0.5em}}}{\phantom{0}4.305} & \multicolumn{2}{@{}c@{}}{\textbf{0.001}} \\
10M & \multicolumn{2}{c@{\hspace{2\tabcolsep}\hspace{0.5em}}}{10.738} & \multicolumn{2}{@{}c@{\hspace{2\tabcolsep}\hspace{0.5em}}}{10.764} & \multicolumn{2}{@{}c@{}}{\textbf{0.001}} \\
\midrule
\multicolumn{7}{@{}l}{\textbf{Model GPU memory (GB)}} \\
128k & \multicolumn{2}{c@{\hspace{2\tabcolsep}\hspace{0.5em}}}{\phantom{0}26.5} & \multicolumn{2}{@{}c@{\hspace{2\tabcolsep}\hspace{0.5em}}}{26.0} & \multicolumn{2}{@{}c@{}}{\textbf{25.5}} \\
1M & \multicolumn{2}{c@{\hspace{2\tabcolsep}\hspace{0.5em}}}{\phantom{0}35.9} & \multicolumn{2}{@{}c@{\hspace{2\tabcolsep}\hspace{0.5em}}}{29.7} & \multicolumn{2}{@{}c@{}}{\textbf{25.5}} \\
4M & \multicolumn{2}{c@{\hspace{2\tabcolsep}\hspace{0.5em}}}{\phantom{0}68.1} & \multicolumn{2}{@{}c@{\hspace{2\tabcolsep}\hspace{0.5em}}}{42.6} & \multicolumn{2}{@{}c@{}}{\textbf{25.5}} \\
10M & \multicolumn{2}{c@{\hspace{2\tabcolsep}\hspace{0.5em}}}{132.5} & \multicolumn{2}{@{}c@{\hspace{2\tabcolsep}\hspace{0.5em}}}{68.4} & \multicolumn{2}{@{}c@{}}{\textbf{25.5}} \\
\midrule
\multicolumn{7}{@{}l}{\textbf{Attention host memory (GB)}} \\
128k & \multicolumn{2}{c@{\hspace{2\tabcolsep}\hspace{0.5em}}}{--} & \multicolumn{2}{@{}c@{\hspace{2\tabcolsep}\hspace{0.5em}}}{--} & \multicolumn{2}{@{}c@{}}{\phantom{0}0.5} \\
1M & \multicolumn{2}{c@{\hspace{2\tabcolsep}\hspace{0.5em}}}{--} & \multicolumn{2}{@{}c@{\hspace{2\tabcolsep}\hspace{0.5em}}}{--} & \multicolumn{2}{@{}c@{}}{\phantom{0}3.9} \\
4M & \multicolumn{2}{c@{\hspace{2\tabcolsep}\hspace{0.5em}}}{--} & \multicolumn{2}{@{}c@{\hspace{2\tabcolsep}\hspace{0.5em}}}{--} & \multicolumn{2}{@{}c@{}}{15.7} \\
10M & \multicolumn{2}{c@{\hspace{2\tabcolsep}\hspace{0.5em}}}{--} & \multicolumn{2}{@{}c@{\hspace{2\tabcolsep}\hspace{0.5em}}}{--} & \multicolumn{2}{@{}c@{}}{39.3} \\
\bottomrule
\end{tabular} {}
\end{table}

\begin{figure}[t]
\centering
\includegraphics[width=\columnwidth]{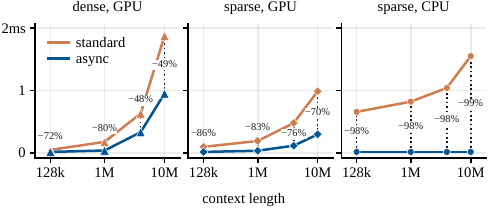}
\caption{
  Decode step latency contributed by attention.
  Measured via difference between model latency with and without attention at layers 10, 20, 30, 40.
  Median over steady-state decode steps after warmup and dethrottling to full GPU clock on one B200.
  Async attention has the lowest latency in all cases.
  Speedup for dense on GPU converges to 2$\times$, governed by sharing KV reads of batched adjacent tokens.
  Async attention on CPU stays below measurement resolution of 12.5\,\textmu s at all tested context lengths.
}
\label{fig:attn-latency}
\end{figure}

\begin{figure}[b]
\centering
\includegraphics[width=\columnwidth]{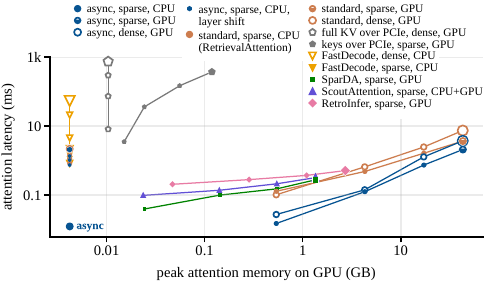}
\caption{
  Attention latency against GPU memory, per layer, at batch size 4.
  (Other batch sizes in \cref{fig:competitor-grid}.)
  For each method, we show its best setting modeled with the same hardware (\cref{tab:hparams}).
  Lines sweep context length (128k--10M).
  Largest symbols at 10M.
  Async attention on CPU (bottom left) has no line due to constant GPU memory (1.1 MB/seq) and latency $<$12.5\,\textmu s (rounded up).
}
\label{fig:competitor-pareto}
\end{figure}

\paragraph{Latency:}
We measure steady-state decode step latency and peak memory as median over decode steps of fresh rollouts, after compilation, warmup, and dethrottling to full GPU clock on one B200 and 2 AMD EPYC 9575F CPUs.
To account for memory access locality in sparse attention, we use real long-context benchmark data (\cref{tab:benchmarks}).
We measure each model with and without its full-attention modules in layers 10, 20, 30, 40.
The difference, divided by four, yields the effective per-layer decode latency and used memory of attention itself, which we refer to as \textit{attention latency} and \textit{attention memory}.
This faithfully captures effects of batching and overlapping (including negative effects like contention, as described in \cref{sec:async-attn-gpu}).
The maximum theoretical speedup of 100\% attention latency reduction would make async attention ``free'' in decode time (but not free in compute or hardware costs).
Results for optimal latency (batch size 1) and up to 10M context are in \cref{fig:headline,fig:attn-latency,tab:efficiency}, and traces are in \cref{fig:traces,fig:sparse-gpu-traces,fig:dense-traces}.
(For comparisons with other methods and batch sizes see \cref{fig:competitor-pareto,fig:competitor-grid}.)
On GPU, across 128k{}--10M context length, async attention reduces the optimal attention latency by 48\%--80\% (1.9--4.9$\times$ speedup) for dense and by 70\%--86\% (3.3--7.5$\times$ speedup) for sparse attention.
On CPU, async attention latency is below our measurement resolution of 12.5\,\textmu s, reaching at least the maximum measurable reduction of 98\%--99\% and an attention speedup of 52--124$\times$.
\Cref{fig:traces} shows the overlap in combined GPU+CPU traces: Without asynchrony, long-running attention and CPU roundtrips sit in the main stream and add to the total model latency, while with async attention they are moved off the critical path of the residual stream and run in the background.

\paragraph{GPU memory against latency:}
Per sequence of 10M context length, a dense attention layer needs 10.7 GB of GPU memory at peak, while sparse attention on GPU needs 10.8 GB. Sparse attention on CPU offloads the KV cache and index (39.3 GB) to the larger and cheaper host memory, so it needs only a constant 1.1 MB on GPU regardless of context.
Compared to the best found alternative, SparDA \citep{fu2026sparda}, async attention on CPU uses 322$\times$ less GPU memory while being $>$22$\times$ faster at batch size 4 (\cref{fig:competitor-pareto}).
Overall, among our compared methods, sparse async attention on CPU is unique in its constant GPU memory and effectively 0\,ms attention latency up to 10M context length.

\begin{figure}[tb]
\centering
\includegraphics{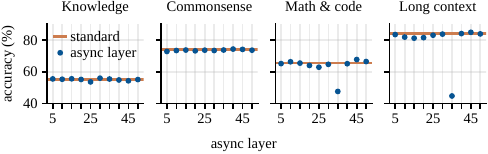}
\caption{
  Sensitivity of the dense standard model to converting a single full-attention layer to async without further training.
}
\label{fig:layer-categories}
\end{figure}

\paragraph{Layer sensitivity:}
We conduct an inference-time ablation on the dense standard model by converting any single full-attention layer to async attention without further training (\cref{fig:layer-categories,app:layers}).
Converting layer 35 collapses accuracy in long context from 84.2{}\% to 44.8{}\% and math\&code from 65.5{}\% to 47.6{}\%.
Every other layer and benchmark category loses at most 3.0{}\,pp.
While this ablation does not imply a specific compound effect of converting multiple layers, it may still help making informed architecture design choices and understanding model behavior.

\begin{figure}[!b]
\centering
\includegraphics[width=\columnwidth]{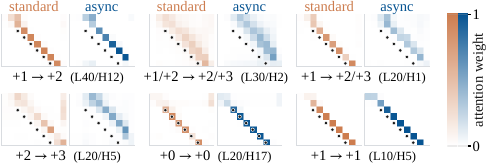}
\caption{
  Attention from query (rows, top to bottom) to needle token (columns) of selected heads.
  Dots: query token = needle token.
  Captions: pattern (standard $\rightarrow$ async) and layer/head (L/H).
}
\label{fig:attention-heads}
\end{figure}

\begin{figure}[!b]
\centering
\includegraphics[width=\columnwidth]{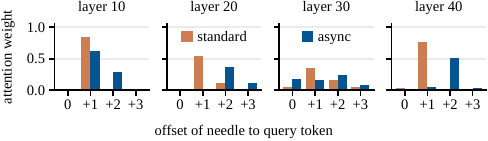}
\caption{
  Attention weight by offset of needle to query token. Mean over three heads per layer with most weight at offsets 1 to 3.
}
\label{fig:attention-offsets}
\end{figure}

\paragraph{Attention patterns:}
\Cref{fig:attention-heads,fig:attention-offsets,app:attention-heads} show averaged attention patterns of standard and async sparse models on NIAH, variable tracking, HotpotQA.
In general, standard heads mostly attend to the next needle token to produce (diagonal $+1$), while async heads attend to the needle token after next ($+2$), so the one-token shifted attention output again arrives at the step that produces this token.
This holds for most heads of layer 40, only for a few heads of the middle layers, whereas layer 10 focuses on $+1$ in both models.
Note also that with one token delay of all attention outputs, $h$-hop attention over $h$ layers needs $h$ decode steps, while the standard model needs a single step.

\section{Future Work}

\paragraph{Async operations:}
Beyond our async attention shifted by one token, async operations allow arbitrary causality-preserving shifts across tokens and layers, and operations other than attention.
Layer shifts and larger token shifts would provide even more scheduling freedom, though likely with accuracy degradation.
Beyond async attention, e.g.\ async MoEs may hide expert communication or offloading.
\paragraph{Sequence parallelism:} Token shifting alone neither speeds up nor slows down sequence-parallel prefill or training, since in these cases all tokens are processed at once.
In contrast, a layer shift would let attention overlap with subsequent layers, even in sequence-parallel cases and independent of the economics of pipeline parallelism.
Combined with KV sharing across such layers, this could also make use of shared HBM reads via batched execution.
\paragraph{Hierarchical storage and compute:} Our hybrid CPU--GPU system splits the KV cache by position, such that the GPU attends densely to a prefix and a sliding window while the CPU runs approximate sparse attention over the rest.
Other work caches KV entries on the GPU by recent or frequent use \citep{xiao2024infllm,zhang2025pqcache,chen2026retroinfer} or prefetches them by predicted use \citep{lee2024infinigen,fu2026sparda}.
Future work may combine this with async attention and expand data placement across the wider storage/cache hierarchy.
Each tier may have its own latency-hiding asynchrony, with predictive and recency-based transfers between tiers, yielding shorter delays for more frequently or ad-hoc accessed entries.
Overall, this aligns with holistic AI system engineering, having hardware-software co-design in mind.

\section{Conclusion}

We introduced async attention, which adds attention outputs in later steps instead of where queries are produced.
By taking slow operations off the critical path, asynchrony reduces additive latencies.
During decode, it allows attention to run in parallel with other layers, be batched across steps, or run on CPU while hiding its latency.
Compared to standard attention, average accuracy over benchmark categories drops by 0.3{}\,pp.
In exchange, async attention reduces the attention decode latency across context lengths of 128k{}--10M by 1.9--4.9$\times$ (dense on GPU), 3.3--7.5$\times$ (sparse on GPU), and 52--124$\times$ (sparse on CPU).
The latter keeps attention memory on GPU constant at 1.1 MB regardless of context length, at the cost of host resources.
Overall, delaying the use of an operation's output is a simple concept to gain scheduling freedom and lower decode latency at long contexts.

\clearpage

\section*{Acknowledgments}
We thank the Aleph Alpha Research teams and in particular the data, infrastructure, legal, and training teams.
Their work provided an invaluable foundation for this project.

\section*{Impact Statement}

Our introduction of async attention makes long-context LLM inference faster and running attention on CPU viable.
This can lower the hardware cost per generated token and make long contexts servable on smaller GPUs.
Hence, it could make AI more widely accessible and improve the sovereignty of users.
However, async attention adds no model capabilities beyond efficiency.
So its broader risks are those of the language models it accelerates, potentially increasing their risk factors as well.

\bibliography{references}
\bibliographystyle{icml2026}

\newpage
\appendix
\onecolumn
\raggedbottom
\section{Appendix}

\subsection{Hyperparameters}
\label{app:hparams}

\begin{table}[H]
\centering
\small
\setlength{\tabcolsep}{4.5pt}
\caption{Hyperparameters.}
\label{tab:hparams}
\begin{tabular}{@{}lllll@{}}
\toprule
\multicolumn{5}{@{}l}{\textbf{Model}} \\
\midrule
Layers & \multicolumn{4}{l}{50} \\
Hidden size & \multicolumn{4}{l}{1,024} \\
Vocabulary size & \multicolumn{4}{l}{128,000} \\
Routed experts (total, active) & \multicolumn{4}{l}{384, 6} \\
Shared experts & \multicolumn{4}{l}{1} \\
Expert intermediate size & \multicolumn{4}{l}{192} \\
Activation function & \multicolumn{4}{l}{SwiGLU \citep{shazeer2020glu}} \\
Attention heads (query, KV) & \multicolumn{4}{l}{20, 2} \\
Head size & \multicolumn{4}{l}{128} \\
SWA window size & \multicolumn{4}{l}{512 \citep{beltagy2020longformer}} \\
SWA RoPE base & \multicolumn{4}{l}{2,000 \citep{su2024roformer}} \\
Full-attention layers & \multicolumn{4}{l}{5, 10, \ldots, 50 (NoPE; \citealp{kazemnejad2023nope})} \\
Async layers & \multicolumn{4}{l}{10, 20, 30, 40} \\
Async shift ($n$ tokens, $m$ layers) & \multicolumn{4}{l}{1, 0} \\
Sparse attention top-$k$ & \multicolumn{4}{l}{64, plus prefix and sliding-window suffix of 512} \\
Total parameters & \multicolumn{4}{l}{11.92B} \\
Active parameters per token & \multicolumn{4}{l}{0.65B (excl.\ 0.13B embeddings)} \\
\midrule
\textbf{Training} & Pre-train (shared) & Pre-train (per model) & Mid-train & SFT \\
\midrule
Optimizer steps & 189,876 & 10,000 & 4,768 & 1,100 \\
Warmup steps & 600 & 0 & 50 & 50 \\
Sequence length & 16,384 & 16,384 & 65,536 & 262,144 \\
Batch size (in sequences) & 1,024 & 1,024 & 256 & 64 \\
Tokens & 3.19T & 168B & 80.0B & 18.5B \\
Learning rate schedule & constant & constant & constant & linear to $0.1\times$ over last 200 steps \\
Checkpoint merge \citep{tian2025wsm} & \multicolumn{4}{l}{after mid-training, average last 4 checkpoints, 1,192 steps apart} \\
\multicolumn{5}{@{}l}{Muon (attention, experts; \citealp{jordan2024muon})} \\
\quad Learning rate & $2.57 \times 10^{-3}$ & $2.57 \times 10^{-3}$ & $2.57 \times 10^{-3}$ & $5.0 \times 10^{-4}$ \\
\quad Weight decay & $2^{-13}$ & $2^{-13}$ & $2^{-13}$ & $2^{-12}$ \\
\quad Momentum & \multicolumn{4}{l}{0.95, Nesterov} \\
\quad Update scaling & \multicolumn{4}{l}{spectral norm} \\
\multicolumn{5}{@{}l}{Adam (embeddings, norms; \citealp{kingma2015adam})} \\
\quad Learning rate & $5.13 \times 10^{-3}$ & $5.13 \times 10^{-3}$ & $5.13 \times 10^{-3}$ & $1.0 \times 10^{-3}$ \\
\quad $(\beta_1, \beta_2)$, $\epsilon$ & \multicolumn{4}{l}{$(0.9, 0.95)$, $10^{-15}$} \\
\multicolumn{5}{@{}l}{AdamW (head, router; \citealp{kingma2015adam,loshchilov2019adamw})} \\
\quad Learning rate & $1.60 \times 10^{-4}$ & $1.60 \times 10^{-4}$ & $1.60 \times 10^{-4}$ & $1.25 \times 10^{-5}$ \\
\quad Weight decay & $2^{-13}$ & $2^{-13}$ & $2^{-13}$ & $2^{-12}$ \\
\quad $(\beta_1, \beta_2)$, $\epsilon$ & \multicolumn{4}{l}{$(0.9, 0.95)$, $10^{-15}$} \\
Gradient clipping max.\ norm & \multicolumn{4}{l}{1.0} \\
Precision & \multicolumn{4}{l}{float32 weights and gradient reduction, bfloat16 activations, float32 router} \\
GPUs & 128 & 128 & 128 & 32 \\
Hardware & \multicolumn{4}{l}{nodes of 8 NVIDIA B200 (NVLink 5) and 2 AMD EPYC 9575F, InfiniBand between nodes} \\
\midrule
\multicolumn{5}{@{}l}{\textbf{Inference}} \\
\midrule
Precision on GPU & \multicolumn{4}{l}{bfloat16 weights, activations and KV cache} \\
Precision on CPU & \multicolumn{4}{l}{float16 keys and values, float32 attention} \\
\multicolumn{5}{@{}l}{HNSW \citep{malkov2020hnsw}} \\
\quad Graph degree & \multicolumn{4}{l}{128} \\
\quad Construction beam width & \multicolumn{4}{l}{2000} \\
\quad Search beam width & \multicolumn{4}{l}{256} \\
\quad Top-$k$ & \multicolumn{4}{l}{64} \\
\quad Similarity & \multicolumn{4}{l}{inner product} \\
\multicolumn{5}{@{}l}{Hardware} \\
\quad GPU & \multicolumn{4}{l}{1 NVIDIA B200, 179\,GiB HBM3e, 6.7\,TB/s measured copy} \\
\quad CPU & \multicolumn{4}{l}{2 AMD EPYC 9575F, 1.5\,TiB DDR5, 24 channels, 2 NUMA nodes, 0.62\,TB/s measured copy} \\
\quad GPU--CPU link & \multicolumn{4}{l}{PCIe 5.0 x16, 58\,GB/s measured per direction (pinned host memory)} \\
\bottomrule
\end{tabular}
\end{table}

\newpage

\subsection{Training Data}
\label{app:training_data}

We build on the training data and mixing approaches of \citet{alephalpha2026kolibri}.
The following provides a high-level overview.
For full details, we refer to their report.

Each stage draws from a pool of datasets, mixing them according to sampling weights.
\Cref{tab:training-data} lists the pre-training and mid-training pools by domain and the domain weights of the mid-training mix, while \cref{tab:sft-mix} lists the SFT mix.
Illegal, harmful, toxic, and pirated content is removed, and personal data is redacted from base model training sources.

\paragraph{Pre-training:}
The pool holds 78 English and German datasets with 29.3T materialized tokens in nine domains, spanning web text, code, instruction data, scientific and technical text, and legal and public-sector data.
Its largest web source is the output of an in-house Common Crawl \citep{commoncrawl2026} pipeline with heuristic filtering, language identification, and exact, fuzzy (MinHash) and substring deduplication.
Quality classifiers split the Common Crawl data of each language into five tiers of equal token mass, of which only the top three for English and the top four for German are used.
Each dataset's weight is set with a mixing law fitted on small proxy models, regularized towards a flattened token-count prior, and repeats no dataset more than three times.

\paragraph{Mid-training:}
The pool holds 87 datasets with 12.3T unique tokens in the same nine domains as pre-training.
It is built from public releases and the pre-training datasets, but leaves out 26 datasets of the two pre-training web domains (lower-quality web-crawl tiers and the rephrased and translated German web text).
Datasets are exactly deduplicated across the whole pool.
A mix gives each domain a weight and splits it among the domain's datasets.
\Cref{tab:training-data} shows the domain weights of the hand-set mid-training mix C1, which splits each domain in proportion to its datasets' unique tokens.

\paragraph{SFT:}
The pool holds 73 datasets in 16 groups with 20.7M conversations (\cref{tab:sft-mix}).
43 of the datasets, with 96.8\% of the conversations, cover general chat, instruction following, math, science, code, software engineering, tool calling, and terminal use.
The rest covers German chat, math, and code, long-context, safety, copyright, alignment, and model-identity data.
Each group is sampled in proportion to its number of conversations times an upsampling factor.

\vfill

\begin{table}[H]
\centering
\footnotesize
\setlength{\tabcolsep}{3pt}
\begin{minipage}[t]{0.515\textwidth}
\centering
\caption{
  Pre- and mid-training pools by domain and domain weights for mid-training \citep{alephalpha2026kolibri}.
  Pre-training tokens are materialized tokens.
  Mid-training tokens are unique tokens.
  Domains: English (EN) and German (DE) web and documents, instruction and reasoning (instr.), agentic code and tool use (Agentic), STEM documents and QA-style data, specialized domains (Spec.), safety and alignment (Safety).
}
\label{tab:training-data}
\begin{tabular}{@{}lrrrrr@{}}
\toprule
 & \multicolumn{2}{c}{Pre-training pool} & \multicolumn{2}{c}{Mid-training pool} & Mid mix \\
\cmidrule(lr){2-3} \cmidrule(lr){4-5} \cmidrule(l){6-6}
Domain & Datasets & Tokens (B) & Datasets & Tokens (B) & C1 (\%) \\
\midrule
EN web & 23 & 12,248 & 12 & 4,903 & 33.0 \\
DE web & 16 & 6,712 & 11 & 957 & 19.0 \\
EN instr. & 7 & 3,548 & 8 & 1,269 & 10.0 \\
DE instr. & 3 & 139 & 3 & 41 & 1.0 \\
Code & 3 & 4,323 & 13 & 2,688 & 10.0 \\
Agentic & 1 & 1 & 5 & 605 & 8.5 \\
STEM docs & 7 & 1,462 & 9 & 1,052 & 6.5 \\
STEM QA & 9 & 789 & 11 & 457 & 9.0 \\
Spec. & 9 & 80 & 15 & 301 & 3.0 \\
\midrule
Total & 78 & 29,301 & 87 & 12,273 & 100.0 \\
\bottomrule
\end{tabular}
\end{minipage}\hfill
\begin{minipage}[t]{0.465\textwidth}
\centering
\caption{SFT mix. Datasets, conversations, and upsampling per group, as well as each group's share of the sampling weight (conversations times upsampling).}
\label{tab:sft-mix}
\begin{tabular}{@{}lrrrr@{}}
\toprule
Group & Datasets & Conv.\ (k) & Upsampling & Share (\%) \\
\midrule
General & 2 & 3,887 & $\times$1 & 17.7 \\
Instr.\ following & 7 & 2,844 & $\times$1 & 12.9 \\
Math & 7 & 5,164 & $\times$1 & 23.5 \\
Science & 6 & 3,293 & $\times$1 & 15.0 \\
Code & 2 & 2,692 & $\times$1 & 12.2 \\
SW engineering & 8 & 669 & $\times$1 & 3.0 \\
Tool calling & 7 & 1,290 & $\times$1 & 5.9 \\
Terminal use & 4 & 173 & $\times$1 & 0.8 \\
Safety & 2 & 58 & $\times$0.2 & 0.1 \\
Copyright & 6 & 61 & $\times$0.5 & 0.1 \\
Long context & 2 & 93 & $\times$1 & 0.4 \\
German code & 1 & 11 & $\times$8 & 0.4 \\
German general & 4 & 333 & $\times$4 & 6.1 \\
German math & 4 & 42 & $\times$8 & 1.5 \\
Alignment & 3 & 68 & $\times$1 & 0.3 \\
Model identity & 8 & 0.7 & $\times$32 & 0.1 \\
\midrule
Total & 73 & 20,675 & & 100.0 \\
\bottomrule
\end{tabular}
\end{minipage}
\end{table}

\subsection{Benchmarks}
\label{app:benchmarks}

\begin{table}[H]
\centering
\footnotesize
\caption{
  Benchmarks, with links to data and publications.
}
\label{tab:benchmarks}
\begin{tabular}{@{}ll@{}}
\toprule
Benchmark & Publication \\
\midrule
\multicolumn{2}{@{}l}{\textbf{Knowledge}} \\
\href{https://huggingface.co/datasets/cais/mmlu}{MMLU} & \citet{hendrycks2021mmlu} \\
\href{https://huggingface.co/datasets/allenai/ai2_arc}{ARC-Challenge} & \citet{clark2018arc} \\
\href{https://huggingface.co/datasets/mandarjoshi/trivia_qa}{TriviaQA} & \citet{joshi2017triviaqa} \\
\midrule
\multicolumn{2}{@{}l}{\textbf{Commonsense}} \\
\href{https://huggingface.co/datasets/Rowan/hellaswag}{HellaSwag} & \citet{zellers2019hellaswag} \\
\href{https://huggingface.co/datasets/baber/piqa}{PIQA} & \citet{bisk2020piqa} \\
\midrule
\multicolumn{2}{@{}l}{\textbf{Math \& code}} \\
\href{https://huggingface.co/datasets/openai/gsm8k}{GSM8K} & \citet{cobbe2021gsm8k} \\
\href{https://huggingface.co/datasets/EleutherAI/hendrycks_math}{Minerva Math} & \citet{hendrycks2021math,lewkowycz2022minerva} \\
\href{https://huggingface.co/datasets/openai/openai_humaneval}{HumanEval} & \citet{chen2021humaneval} \\
\href{https://huggingface.co/datasets/google-research-datasets/mbpp}{MBPP} & \citet{austin2021mbpp} \\
\midrule
\multicolumn{2}{@{}l}{\textbf{Long context}} \\
\href{https://github.com/NVIDIA/RULER}{RULER} & \citet{hsieh2024ruler} \\
\href{https://hotpotqa.github.io/}{HotpotQA} & \citet{yang2018hotpotqa} \\
\href{https://huggingface.co/datasets/RMT-team/babilong}{BABILong} & \citet{kuratov2024babilong} \\
\href{https://huggingface.co/datasets/princeton-nlp/HELMET}{HELMET} & \citet{yen2025helmet} \\
\bottomrule
\end{tabular}
\end{table}

\subsection{Layer Sensitivity}
\label{app:layers}

\begin{figure}[H]
\centering
\includegraphics{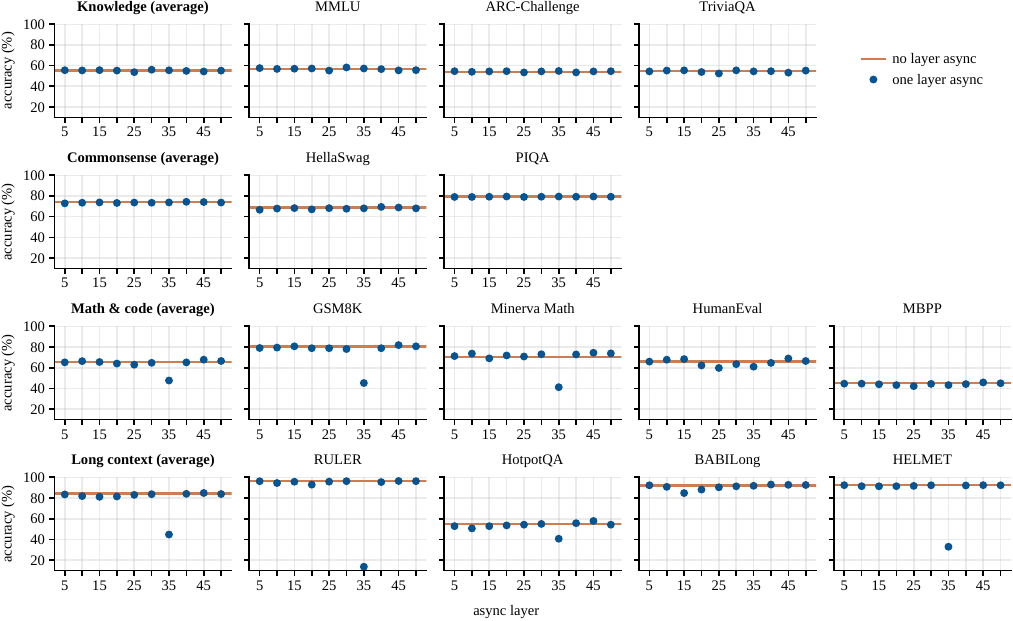}
\caption{
  Sensitivity of the dense standard model to converting a single full-attention layer to async without further training.
}
\end{figure}

\newpage

\subsection{Long-Context Accuracy}

\begin{table}[H]
\centering
\footnotesize
\setlength{\tabcolsep}{3pt}
\caption{
  Long-context benchmark accuracies per task type (left) and context length (right).
}
\begin{minipage}[t]{0.55\textwidth}\vspace{0pt}\centering
\begin{tabular}{@{}lc@{\hspace{\tabcolsep}}c@{\hspace{2\tabcolsep}\hspace{0.5em}}c@{\hspace{\tabcolsep}}c@{\hspace{2\tabcolsep}\hspace{0.5em}}c@{\hspace{\tabcolsep}}c@{}}
\toprule
Task & \multicolumn{2}{c@{\hspace{2\tabcolsep}\hspace{0.5em}}}{dense} & \multicolumn{2}{@{}c@{\hspace{2\tabcolsep}\hspace{0.5em}}}{sparse} & \multicolumn{2}{@{}c@{}}{sparse} \\
 & \multicolumn{2}{c@{\hspace{2\tabcolsep}\hspace{0.5em}}}{GPU} & \multicolumn{2}{@{}c@{\hspace{2\tabcolsep}\hspace{0.5em}}}{GPU} & \multicolumn{2}{@{}c@{}}{CPU} \\
\cmidrule(lr){2-3}\cmidrule(lr){4-5}\cmidrule(l){6-7}
 & Std. & Async & Std. & Async & Std. & Async \\
\midrule
\multicolumn{7}{@{}l}{\textbf{RULER}} \\
Common words & \phantom{0}74.6 & \phantom{0}70.6 & \phantom{0}70.0 & \phantom{0}67.0 & \phantom{0}68.1 & \phantom{0}66.6 \\
Frequent words & \phantom{0}99.8 & \phantom{0}98.8 & \phantom{0}99.3 & \phantom{0}99.3 & \phantom{0}99.0 & \phantom{0}99.5 \\
NIAH multi-key 1 & 100.0 & \phantom{0}99.3 & 100.0 & 100.0 & \phantom{0}95.7 & \phantom{0}97.1 \\
NIAH multi-key 2 & \phantom{0}99.3 & \phantom{0}99.3 & 100.0 & \phantom{0}97.1 & \phantom{0}92.9 & \phantom{0}87.1 \\
NIAH multi-key 3 & \phantom{0}95.7 & \phantom{0}95.0 & \phantom{0}99.3 & \phantom{0}99.3 & \phantom{0}81.4 & \phantom{0}86.4 \\
NIAH multi-query & 100.0 & \phantom{0}99.8 & 100.0 & 100.0 & \phantom{0}99.5 & 100.0 \\
NIAH multi-value & 100.0 & 100.0 & 100.0 & 100.0 & \phantom{0}99.6 & \phantom{0}99.1 \\
NIAH single 1 & 100.0 & \phantom{0}99.3 & 100.0 & 100.0 & 100.0 & \phantom{0}89.3 \\
NIAH single 2 & 100.0 & 100.0 & 100.0 & 100.0 & \phantom{0}99.3 & 100.0 \\
NIAH single 3 & 100.0 & 100.0 & 100.0 & 100.0 & \phantom{0}99.3 & \phantom{0}96.4 \\
SQuAD QA & \phantom{0}90.0 & \phantom{0}89.3 & \phantom{0}93.6 & \phantom{0}83.6 & \phantom{0}87.9 & \phantom{0}78.6 \\
Variable tracking & 100.0 & \phantom{0}99.7 & 100.0 & \phantom{0}99.4 & 100.0 & \phantom{0}98.6 \\
\textbf{Average} & \phantom{0}\textbf{96.6} & \phantom{0}95.9 & \phantom{0}\textbf{96.8} & \phantom{0}95.5 & \phantom{0}\textbf{93.6} & \phantom{0}91.6 \\
\midrule
\multicolumn{7}{@{}l}{\textbf{HotpotQA}} \\
HotpotQA & \phantom{0}55.0 & \phantom{0}57.9 & \phantom{0}47.1 & \phantom{0}46.4 & \phantom{0}43.6 & \phantom{0}46.4 \\
\midrule
\multicolumn{7}{@{}l}{\textbf{BABILong}} \\
qa1: one fact & \phantom{0}97.1 & \phantom{0}97.9 & \phantom{0}98.6 & \phantom{0}95.0 & \phantom{0}94.3 & \phantom{0}93.6 \\
qa2: two facts & \phantom{0}85.0 & \phantom{0}80.7 & \phantom{0}89.3 & \phantom{0}83.6 & \phantom{0}83.6 & \phantom{0}77.9 \\
qa3: three facts & \phantom{0}82.9 & \phantom{0}75.7 & \phantom{0}82.1 & \phantom{0}76.4 & \phantom{0}79.3 & \phantom{0}72.9 \\
qa4: two-arg.\ relations & 100.0 & \phantom{0}97.1 & \phantom{0}99.3 & \phantom{0}97.1 & \phantom{0}89.3 & \phantom{0}82.9 \\
qa5: three-arg.\ relations & \phantom{0}95.7 & \phantom{0}98.6 & \phantom{0}95.0 & 100.0 & \phantom{0}95.7 & \phantom{0}97.9 \\
qa6: yes/no & \phantom{0}98.6 & \phantom{0}99.3 & 100.0 & \phantom{0}96.4 & \phantom{0}86.4 & \phantom{0}82.9 \\
qa7: counting & \phantom{0}90.0 & \phantom{0}88.6 & \phantom{0}91.4 & \phantom{0}87.9 & \phantom{0}84.3 & \phantom{0}77.9 \\
qa8: lists/sets & \phantom{0}80.7 & \phantom{0}85.7 & \phantom{0}75.7 & \phantom{0}82.1 & \phantom{0}72.9 & \phantom{0}80.7 \\
qa9: negation & \phantom{0}99.3 & \phantom{0}98.6 & \phantom{0}98.6 & \phantom{0}92.9 & \phantom{0}89.3 & \phantom{0}88.6 \\
qa10: indefinite & \phantom{0}93.6 & \phantom{0}92.9 & \phantom{0}87.9 & \phantom{0}95.0 & \phantom{0}81.4 & \phantom{0}88.6 \\
\textbf{Average} & \phantom{0}\textbf{92.3} & \phantom{0}91.5 & \phantom{0}\textbf{91.8} & \phantom{0}90.6 & \phantom{0}\textbf{85.6} & \phantom{0}84.4 \\
\midrule
\multicolumn{7}{@{}l}{\textbf{HELMET}} \\
recall: JSON key-value & 100.0 & 100.0 & 100.0 & 100.0 & \phantom{0}97.5 & 100.0 \\
recall: NIAH multi-key 2 & 100.0 & 100.0 & 100.0 & 100.0 & \phantom{0}93.3 & \phantom{0}96.7 \\
recall: NIAH multi-key 3 & 100.0 & 100.0 & \phantom{0}99.2 & \phantom{0}99.2 & \phantom{0}85.8 & \phantom{0}96.7 \\
recall: NIAH multi-value & 100.0 & 100.0 & 100.0 & \phantom{0}99.8 & 100.0 & \phantom{0}98.5 \\
ICL: Banking77 & \phantom{0}96.2 & \phantom{0}90.0 & \phantom{0}97.5 & \phantom{0}91.3 & \phantom{0}97.5 & \phantom{0}91.3 \\
ICL: Clinic150 & 100.0 & 100.0 & \phantom{0}96.2 & \phantom{0}97.5 & \phantom{0}96.2 & \phantom{0}96.2 \\
ICL: NLU & \phantom{0}92.5 & \phantom{0}95.0 & \phantom{0}92.5 & \phantom{0}93.8 & \phantom{0}88.8 & \phantom{0}92.5 \\
ICL: TREC coarse & 100.0 & 100.0 & \phantom{0}95.0 & 100.0 & \phantom{0}96.2 & 100.0 \\
ICL: TREC fine & \phantom{0}86.2 & \phantom{0}86.2 & \phantom{0}87.5 & \phantom{0}88.8 & \phantom{0}87.5 & \phantom{0}88.8 \\
RAG: Natural Questions & \phantom{0}53.8 & \phantom{0}51.2 & \phantom{0}48.8 & \phantom{0}42.5 & \phantom{0}48.7 & \phantom{0}43.8 \\
RAG: TriviaQA & \phantom{0}80.0 & \phantom{0}82.5 & \phantom{0}71.2 & \phantom{0}85.0 & \phantom{0}70.0 & \phantom{0}81.2 \\
\textbf{Average} & \phantom{0}\textbf{92.7} & \phantom{0}92.4 & \phantom{0}91.0 & \phantom{0}\textbf{91.8} & \phantom{0}88.1 & \phantom{0}\textbf{90.5} \\
\bottomrule
\end{tabular} {}
\end{minipage}\hfill
\begin{minipage}[t]{0.43\textwidth}\vspace{0pt}\centering
\begin{tabular}{@{}lc@{\hspace{\tabcolsep}}c@{\hspace{2\tabcolsep}\hspace{0.5em}}c@{\hspace{\tabcolsep}}c@{\hspace{2\tabcolsep}\hspace{0.5em}}c@{\hspace{\tabcolsep}}c@{}}
\toprule
Length & \multicolumn{2}{c@{\hspace{2\tabcolsep}\hspace{0.5em}}}{dense} & \multicolumn{2}{@{}c@{\hspace{2\tabcolsep}\hspace{0.5em}}}{sparse} & \multicolumn{2}{@{}c@{}}{sparse} \\
 & \multicolumn{2}{c@{\hspace{2\tabcolsep}\hspace{0.5em}}}{GPU} & \multicolumn{2}{@{}c@{\hspace{2\tabcolsep}\hspace{0.5em}}}{GPU} & \multicolumn{2}{@{}c@{}}{CPU} \\
\cmidrule(lr){2-3}\cmidrule(lr){4-5}\cmidrule(l){6-7}
 & Std. & Async & Std. & Async & Std. & Async \\
\midrule
\multicolumn{7}{@{}l}{\textbf{RULER}} \\
16k & \phantom{0}99.5 & \phantom{0}98.6 & \phantom{0}99.0 & \phantom{0}97.9 & 98.1 & 98.0 \\
32k & \phantom{0}99.1 & \phantom{0}98.8 & \phantom{0}99.0 & \phantom{0}98.5 & 96.9 & 98.5 \\
64k & \phantom{0}99.5 & \phantom{0}99.0 & \phantom{0}99.1 & \phantom{0}97.7 & 98.0 & 97.7 \\
128k & \phantom{0}99.4 & \phantom{0}98.9 & \phantom{0}99.1 & \phantom{0}98.2 & 98.4 & 97.4 \\
256k & \phantom{0}98.9 & \phantom{0}98.8 & \phantom{0}98.9 & \phantom{0}97.5 & 95.9 & 94.4 \\
512k & \phantom{0}93.1 & \phantom{0}90.6 & \phantom{0}91.4 & \phantom{0}89.5 & 83.7 & 82.4 \\
1M & \phantom{0}86.8 & \phantom{0}86.8 & \phantom{0}91.4 & \phantom{0}89.0 & 83.8 & 72.5 \\
\textbf{Average} & \phantom{0}\textbf{96.6} & \phantom{0}95.9 & \phantom{0}\textbf{96.8} & \phantom{0}95.5 & \textbf{93.6} & 91.6 \\
\midrule
\multicolumn{7}{@{}l}{\textbf{HotpotQA}} \\
16k & \phantom{0}60.0 & \phantom{0}65.0 & \phantom{0}55.0 & \phantom{0}55.0 & 50.0 & 55.0 \\
32k & \phantom{0}55.0 & \phantom{0}65.0 & \phantom{0}55.0 & \phantom{0}60.0 & 55.0 & 60.0 \\
64k & \phantom{0}55.0 & \phantom{0}65.0 & \phantom{0}55.0 & \phantom{0}60.0 & 50.0 & 60.0 \\
128k & \phantom{0}55.0 & \phantom{0}60.0 & \phantom{0}50.0 & \phantom{0}45.0 & 50.0 & 45.0 \\
256k & \phantom{0}55.0 & \phantom{0}55.0 & \phantom{0}50.0 & \phantom{0}40.0 & 45.0 & 40.0 \\
512k & \phantom{0}55.0 & \phantom{0}50.0 & \phantom{0}35.0 & \phantom{0}35.0 & 30.0 & 35.0 \\
1M & \phantom{0}50.0 & \phantom{0}45.0 & \phantom{0}30.0 & \phantom{0}30.0 & 25.0 & 30.0 \\
\textbf{Average} & \phantom{0}55.0 & \phantom{0}\textbf{57.9} & \phantom{0}\textbf{47.1} & \phantom{0}46.4 & 43.6 & \textbf{46.4} \\
\midrule
\multicolumn{7}{@{}l}{\textbf{BABILong}} \\
16k & \phantom{0}95.0 & \phantom{0}94.0 & \phantom{0}94.0 & \phantom{0}95.0 & 92.0 & 92.5 \\
32k & \phantom{0}94.0 & \phantom{0}94.5 & \phantom{0}93.0 & \phantom{0}92.5 & 92.5 & 90.0 \\
64k & \phantom{0}95.5 & \phantom{0}96.0 & \phantom{0}92.5 & \phantom{0}91.0 & 89.0 & 90.5 \\
128k & \phantom{0}93.0 & \phantom{0}93.5 & \phantom{0}92.5 & \phantom{0}92.0 & 86.0 & 86.5 \\
256k & \phantom{0}92.0 & \phantom{0}93.0 & \phantom{0}94.0 & \phantom{0}90.5 & 88.5 & 85.5 \\
512k & \phantom{0}93.5 & \phantom{0}88.5 & \phantom{0}90.0 & \phantom{0}89.5 & 79.0 & 77.0 \\
1M & \phantom{0}83.0 & \phantom{0}81.0 & \phantom{0}86.5 & \phantom{0}84.0 & 72.5 & 68.5 \\
\textbf{Average} & \phantom{0}\textbf{92.3} & \phantom{0}91.5 & \phantom{0}\textbf{91.8} & \phantom{0}90.6 & \textbf{85.6} & 84.4 \\
\midrule
\multicolumn{7}{@{}l}{\textbf{HELMET}} \\
16k & \phantom{0}92.3 & \phantom{0}90.9 & \phantom{0}90.9 & \phantom{0}91.8 & 89.5 & 90.9 \\
32k & \phantom{0}90.5 & \phantom{0}92.7 & \phantom{0}90.5 & \phantom{0}91.3 & 88.6 & 90.2 \\
64k & \phantom{0}92.7 & \phantom{0}91.4 & \phantom{0}88.6 & \phantom{0}90.0 & 89.1 & 90.2 \\
128k & \phantom{0}91.4 & \phantom{0}90.5 & \phantom{0}89.5 & \phantom{0}90.0 & 86.8 & 89.5 \\
256k & 100.0 & 100.0 & 100.0 & 100.0 & 86.7 & 94.2 \\
512k & 100.0 & 100.0 & \phantom{0}98.3 & \phantom{0}98.3 & 83.3 & 91.2 \\
\textbf{Average} & \phantom{0}\textbf{92.7} & \phantom{0}92.4 & \phantom{0}91.0 & \phantom{0}\textbf{91.8} & 88.1 & \textbf{90.5} \\
\bottomrule
\end{tabular} {}
\end{minipage}
\end{table}

\newpage

\subsection{Async Schedules}
\label{app:efficiency-all}

\begin{table}[H]
\centering
\footnotesize
\setlength{\tabcolsep}{3pt}
\caption{
  Decode latency with several async schedules described in \cref{sec:async-attn-gpu,sec:async-attn-cpu}.
  Measured like \cref{fig:attn-latency}.
}
\begin{tabular}{@{}llr@{\hspace{\tabcolsep}}r@{\hspace{2\tabcolsep}\hspace{0.5em}}r@{\hspace{\tabcolsep}}r@{\hspace{2\tabcolsep}\hspace{0.5em}}r@{\hspace{\tabcolsep}}r@{\hspace{2\tabcolsep}\hspace{0.5em}}r@{\hspace{\tabcolsep}}r@{}}
\toprule
 & & \multicolumn{2}{c@{\hspace{2\tabcolsep}\hspace{0.5em}}}{128k} & \multicolumn{2}{@{}c@{\hspace{2\tabcolsep}\hspace{0.5em}}}{1M} & \multicolumn{2}{@{}c@{\hspace{2\tabcolsep}\hspace{0.5em}}}{4M} & \multicolumn{2}{@{}c@{}}{10M} \\
\cmidrule(lr){3-4}\cmidrule(lr){5-6}\cmidrule(lr){7-8}\cmidrule(l){9-10}
Attention & Schedule & model & attention & model & attention & model & attention & model & attention \\
 &  & (ms) & (\textmu s) & (ms) & (\textmu s) & (ms) & (\textmu s) & (ms) & (\textmu s) \\
\midrule
\multicolumn{10}{@{}l}{\textbf{Dense on GPU}} \\
Standard & standard & 4.86 & 45\phantom{.0} & 6.21 & 174\phantom{.0} & 10.99 & 630\phantom{.0} & 22.53 & 1878\phantom{.0} \\
Async & parallel, 32 splits & 4.71 & \raisebox{0.3ex}{\scalebox{0.8}{$<$}}12.5 & \textbf{5.66} & \textbf{36}\phantom{.0} & 11.00 & 632\phantom{.0} & 22.67 & 1913\phantom{.0} \\
 & parallel, 64 splits & \textbf{4.68} & \raisebox{0.3ex}{\scalebox{0.8}{$<$}}\textbf{12.5} & 5.84 & 81\phantom{.0} & 9.87 & 351\phantom{.0} & 22.19 & 1795\phantom{.0} \\
 & parallel, 74 splits & 4.76 & 20\phantom{.0} & 6.07 & 140\phantom{.0} & 10.80 & 583\phantom{.0} & 22.31 & 1824\phantom{.0} \\
 & layers 30 and 40 deferred, 32/32/48/64 KV splits & 4.74 & 14\phantom{.0} & 5.85 & 84\phantom{.0} & 11.00 & 633\phantom{.0} & 23.02 & 2001\phantom{.0} \\
 & batched & 4.80 & 31\phantom{.0} & 5.91 & 98\phantom{.0} & \textbf{9.79} & \textbf{330}\phantom{.0} & \textbf{18.82} & \textbf{951}\phantom{.0} \\
\midrule
\multicolumn{10}{@{}l}{\textbf{Sparse on GPU}} \\
Standard & standard & 4.86 & 95\phantom{.0} & 5.29 & 189\phantom{.0} & 6.59 & 477\phantom{.0} & 8.93 & 987\phantom{.0} \\
Async & parallel, 32 splits & \textbf{4.51} & \raisebox{0.3ex}{\scalebox{0.8}{$<$}}\textbf{12.5} & 4.69 & 40\phantom{.0} & 5.19 & 128\phantom{.0} & 6.77 & 446\phantom{.0} \\
 & parallel, 40 splits & 4.52 & \raisebox{0.3ex}{\scalebox{0.8}{$<$}}12.5 & \textbf{4.66} & \textbf{32}\phantom{.0} & \textbf{5.13} & \textbf{113}\phantom{.0} & 6.68 & 425\phantom{.0} \\
 & parallel, 48 splits & 4.54 & 15\phantom{.0} & 4.67 & 35\phantom{.0} & 5.17 & 123\phantom{.0} & \textbf{6.16} & \textbf{295}\phantom{.0} \\
 & batched & 4.83 & 87\phantom{.0} & 5.05 & 129\phantom{.0} & 5.82 & 284\phantom{.0} & 7.23 & 561\phantom{.0} \\
\midrule
\multicolumn{10}{@{}l}{\textbf{Sparse on CPU}} \\
Standard & standard & 7.26 & 656\phantom{.0} & 7.94 & 820\phantom{.0} & 8.92 & 1041\phantom{.0} & 11.15 & 1552\phantom{.0} \\
Async & parallel & \textbf{4.57} & \raisebox{0.3ex}{\scalebox{0.8}{$<$}}\textbf{12.5} & \textbf{4.63} & \raisebox{0.3ex}{\scalebox{0.8}{$<$}}\textbf{12.5} & \textbf{4.75} & \raisebox{0.3ex}{\scalebox{0.8}{$<$}}\textbf{12.5} & \textbf{4.92} & \raisebox{0.3ex}{\scalebox{0.8}{$<$}}\textbf{12.5} \\
\bottomrule
\end{tabular} {}
\end{table}

\begin{figure}[H]
\centering
\includegraphics[width=\textwidth]{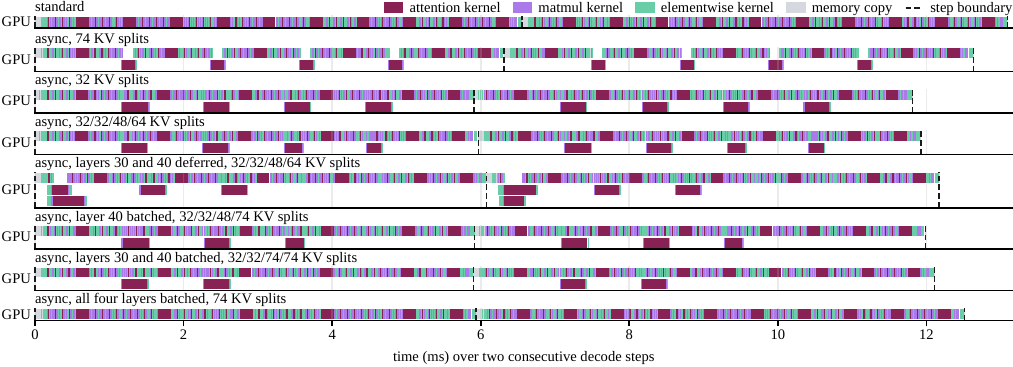}
\caption{
  Traces with dense attention on GPU at 1M context under async schedules described in \cref{sec:async-attn-gpu}.
  Otherwise like \cref{fig:traces}.
}
\label{fig:dense-traces}
\end{figure}

\newpage

\subsection{Method Comparison}

\begin{figure}[H]
\centering
\includegraphics[width=\textwidth]{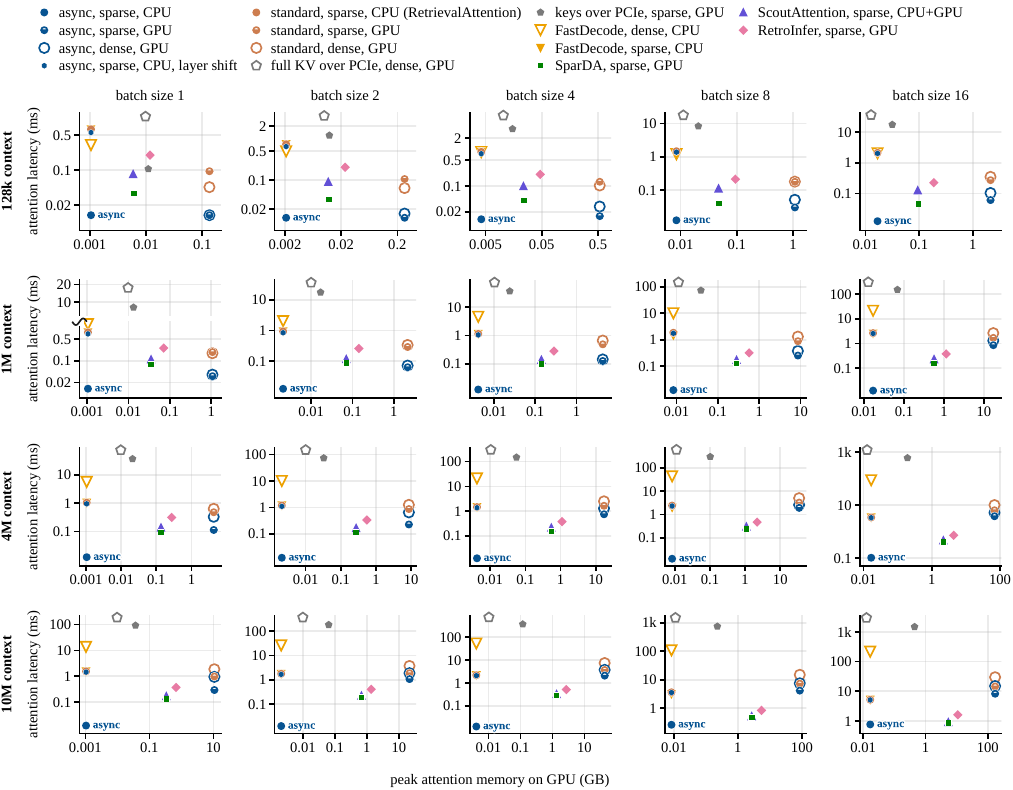}
\caption{
  Attention decode latency against GPU memory per layer for various batch sizes and per context length.
  Otherwise like \cref{fig:competitor-pareto}.
}
\label{fig:competitor-grid}
\end{figure}

\newpage

\subsection{Attention Patterns}
\label{app:attention-heads}

\begin{figure}[H]
\centering
\includegraphics[width=\textwidth]{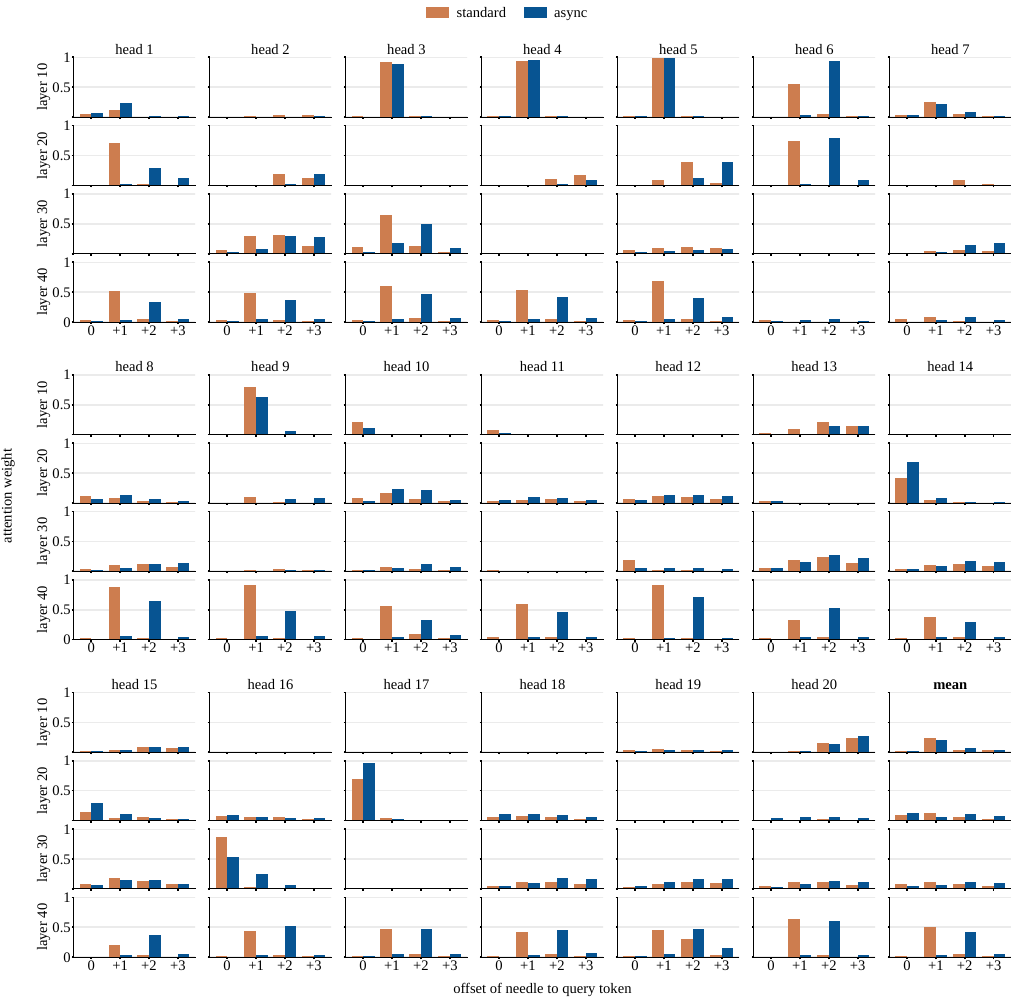}
\caption{
  Attention weight by offset of needle to query token, per full-attention layer and head.
}
\end{figure}

\newpage

\begin{figure}[H]
\centering
\includegraphics[width=\textwidth]{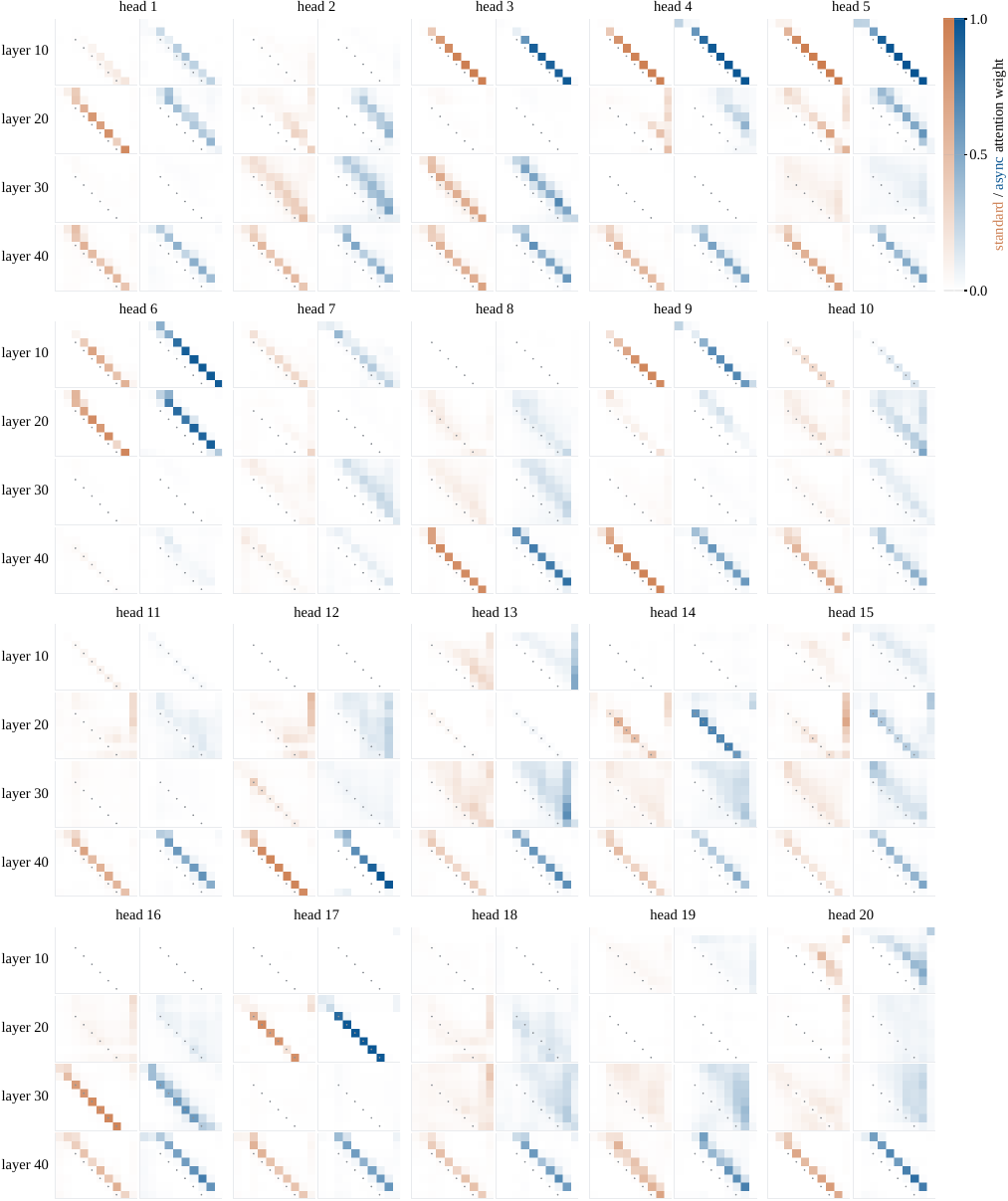}
\caption{
  Attention weight from query (rows, top to bottom) to needle token (columns), per full-attention layer and head.
  Shown as pairs of standard and async attention (left/right, orange/blue).
  The dots on the diagonal mark where query token ID and needle token ID match.
}
\end{figure}

\end{document}